\documentclass[10pt,conference]{IEEEtran}

\usepackage[T1]{fontenc}
\usepackage[utf8]{inputenc}
\usepackage{microtype}
\IfFileExists{beramono.sty}{\usepackage[scaled=.8]{beramono}}{}
\usepackage[abbreviations]{foreign}
\usepackage{balance}
\usepackage{booktabs}
\usepackage{amsmath}
\usepackage{tabularx}
\usepackage{array}
\usepackage{xspace}
\usepackage{enumitem}
\usepackage{balance}
\usepackage{listings}
\usepackage{xcolor}
\usepackage{xurl}
\usepackage{graphicx}
\usepackage{tikz}
\usepackage{todonotes}
\usepackage{mdframed}
\usepackage{hyperref}
\usepackage{cleveref}

\newcommand{\summary}[1]{\begin{mdframed}[backgroundcolor=black!5, topline=false, rightline=false,  leftline=true, bottomline=false,  linewidth=2pt, linecolor=black!70, nobreak=false, innertopmargin=4pt, innerbottommargin=4pt, skipabove=4pt, skipbelow=4pt, innerleftmargin=4pt, innerrightmargin=4pt]\noindent{#1}\end{mdframed}}

\usetikzlibrary{arrows.meta,positioning,calc}

\definecolor{modelblue}{RGB}{37,99,235}
\definecolor{modelorange}{RGB}{194,65,12}
\definecolor{modelgreen}{RGB}{21,128,61}
\definecolor{finalcolor}{RGB}{37,99,235}
\definecolor{chaincolor}{RGB}{21,128,61}
\definecolor{tracecolor}{RGB}{194,65,12}

\tikzset{
  rb axis/.style={draw=gray!55, line width=0.65pt},
  rb grid/.style={draw=gray!18, line width=0.45pt},
  rb panel title/.style={draw=gray!60, fill=gray!4, rounded corners=2pt, align=center, inner sep=3pt, font=\scriptsize},
  rb legend/.style={font=\scriptsize},
  rb method/.style={draw=modelblue!70, fill=modelblue!5, rounded corners=2pt, minimum height=0.52cm, align=center, font=\scriptsize},
  rb code/.style={draw=gray!70, fill=gray!4, rounded corners=2pt, align=left, inner sep=5pt, font=\scriptsize},
  rb edge/.style={->, gray!75, line width=0.75pt},
  rb optional edge/.style={->, dashed, modelorange!80, line width=0.85pt},
  rb value/.style={font=\tiny},
  rb tick/.style={font=\scriptsize}
}

\newcommand{\benchmark}{ReachabilityBench\xspace}
\newcommand{\genalgo}{ReachabilityGen\xspace}

\newcommand{\true}{\textsc{True}\xspace}
\newcommand{\false}{\textsc{False}\xspace}
\newcommand{\researchq}[1]{\textbf{RQ#1}}

\newcommand{\secref}[1]{\hyperref[#1]{Section~\ref*{#1}}}
\newcommand{\figref}[1]{\hyperref[#1]{Figure~\ref*{#1}}}
\newcommand{\figpanelref}[2]{\hyperref[#1]{Figure~\ref*{#1}#2}}
\newcommand{\tabref}[1]{\hyperref[#1]{Table~\ref*{#1}}}

\providecommand{\Description}[1]{}

\usepackage{pgfplots}
\usepgfplotslibrary{groupplots}
\pgfplotsset{compat=1.17}
\definecolor{rbInk}{HTML}{263238}
\definecolor{rbMuted}{HTML}{667078}
\definecolor{rbRule}{HTML}{BAC1C6}
\definecolor{rbPaper}{HTML}{F5F7F8}
\definecolor{modelblue}{HTML}{0072B2}
\definecolor{modelorange}{HTML}{D55E00}
\tikzset{
  rb diagram/.style={font=\sffamily\footnotesize, text=rbInk, >=Latex},
  rb method/.style={draw=rbInk, fill=white, line width=0.65pt,
    rounded corners=1pt, minimum height=0.52cm, minimum width=0.85cm,
    inner sep=3pt, align=center, font=\sffamily\footnotesize},
  rb edge/.style={->, draw=rbInk, line width=0.7pt},
  rb optional edge/.style={rb edge, dashed},
  rb annotation/.style={font=\sffamily\scriptsize, text=rbMuted,
    fill=white, inner sep=2pt, align=center},
  rb block/.style={draw=rbRule, fill=rbPaper, line width=0.65pt,
    rounded corners=1pt, text width=2.35cm, minimum height=1.25cm,
    inner sep=5pt, align=center, font=\sffamily\footnotesize},
  rb heading/.style={font=\sffamily\footnotesize\bfseries, text=rbInk},
  rb note/.style={font=\sffamily\scriptsize, text=rbMuted, align=center},
  rb query/.style={draw=rbRule, fill=rbPaper, line width=0.55pt,
    rounded corners=1pt, inner sep=5pt, align=left,
    font=\sffamily\footnotesize}
}
\pgfplotsset{
  rb score axis/.style={
    width=8.1cm, height=4.9cm, ymin=0, ymax=100,
    ytick={0,25,50,75,100}, axis lines=left,
    axis line style={draw=rbRule, line width=0.6pt, -},
    tick style={draw=rbRule}, tick align=outside,
    ymajorgrids=true, grid style={draw=rbRule!55, line width=0.3pt},
    font=\sffamily\footnotesize,
    tick label style={font=\sffamily\scriptsize, text=rbMuted},
    label style={font=\sffamily\footnotesize, text=rbInk},
    title style={font=\sffamily\footnotesize\bfseries, text=rbInk},
    ylabel={Correctness (\%)}, scaled ticks=false,
    legend style={draw=none, fill=none, font=\sffamily\scriptsize,
      /tikz/every even column/.append style={column sep=9pt}},
    legend cell align=left, clip=false
  },
  rb gemma/.style={color=modelorange, mark=*, mark size=1.8pt, line width=0.9pt},
  rb qwen/.style={color=modelblue, mark=square*, mark size=1.8pt, line width=0.9pt},
  rb path/.style={dashed, mark options={solid}},
  rb answer/.style={solid}
}

\definecolor{keywordscolor}{RGB}{0, 51, 179}
\definecolor{stringcolor}{RGB}{6, 125, 23}
\definecolor{commentscolor}{RGB}{140, 140, 140}
\definecolor{annotationscolor}{RGB}{100, 100, 100}
\definecolor{lstbgcolor}{RGB}{251, 251, 251}

\hypersetup{
  hidelinks,
  colorlinks=false,
  linkcolor=blue,
  citecolor=blue,
  urlcolor=blue
}

\title{ReachabilityBench: Diagnosing LLMs on\\Controlled Method-Reachability Tasks}

\author{
  \IEEEauthorblockN{Nolan Bizon}
  \IEEEauthorblockA{
    Univ. Bordeaux, CNRS, Bordeaux INP,\\
    LaBRI, UMR 5800,\\
    F-33400 Talence, France\\
    nolan.bizon@labri.fr
  }
  \and
  \IEEEauthorblockN{Romain Robbes}
  \IEEEauthorblockA{
    Univ. Bordeaux, CNRS, Bordeaux INP,\\
    LaBRI, UMR 5800,\\
    F-33400 Talence, France\\
    romain.robbes@labri.fr
  }
  \and
  \IEEEauthorblockN{Thomas Degueule}
  \IEEEauthorblockA{
    Univ. Bordeaux, CNRS, Bordeaux INP,\\
    LaBRI, UMR 5800,\\
    F-33400 Talence, France\\
    thomas.degueule@labri.fr
  }
}
\begin{document}
\pagestyle{plain}
\maketitle

\begin{abstract}
Large language models have been used for a variety of software engineering tasks. Existing benchmarks assess these models mostly based on the correctness of their answers. However, such an assessment provides little information about why models produce correct or incorrect answers.
In this paper, we present ReachabilityBench, a benchmark for investigating method reachability in Java programs. The benchmark consists of 1,232 Java classes and 46,656 method-reachability questions. We construct the Java programs from call graphs produced by a configurable generation algorithm. The algorithm controls the structure of the programs, as well as the values used to evaluate conditions that govern method calls.
We consider both the correctness of reachability answers and the validity of reported traces. Our results show that models achieve higher accuracy in answering reachability questions than in generating valid traces.
We find that models struggle with more complex scenarios, involving conditionals, long distances, and larger context sizes. 

\end{abstract}


\section{Introduction}

Large language models (LLMs) have become widely used in software engineering, supporting a variety of tasks, such as program understanding, debugging, code review, and code generation. Several benchmarks have been proposed to evaluate their effectiveness on problems similar to those encountered by developers, including HumanEval and SWE-bench~\cite{chen2021codex,jimenez2024swebench}.

Existing benchmarks, however, mainly focus on whether a model can successfully solve a given task. A limitation of such evaluations is that they provide little information about the reasons for the model's success or failure. In particular, a task may require several capabilities, making it difficult to identify which aspects of the task affect the result. This motivates the need for more focused benchmarks that allow specific capabilities to be studied under controlled conditions.

One such capability is method reachability, which involves determining whether a given method can be reached through a sequence of method calls. Reasoning about method reachability is important in several software engineering tasks~\cite{sillito2006questions,latoza2010developers}. Studying this capability separately can help us better understand how LLMs analyze program execution.

In this paper, we propose \benchmark, a Java benchmark for analyzing the behavior of LLMs on a controlled method-reachability task. In \benchmark, each task involves a Java class declaring a set of methods: the task is to determine whether a given target method can be reached from a given source method. This requires following method calls and determining whether calls guarded by conditions are executed for the given values.

The key idea of \benchmark is to use automatically generated Java programs for which the execution semantics is known. The programs are generated from call structures using a separate construction algorithm, and \benchmark consists of the final dataset produced by this algorithm. Each prompt specifies where execution begins and the values used during execution. The prompt states that the program represents a concrete and deterministic execution without external inputs.

The construction algorithm allows us to vary the difficulty of the task by changing the call structure and the values controlling the execution of guarded calls. We also select questions at different distances between the source and target methods. By varying these parameters, we investigate how the program structure, the values used during execution, and the query distance affect the final answers and the generated traces.

For each question, the model produces two outputs: a \emph{final answer}, indicating whether the target method is reached, and a \emph{trace}, reporting an exploration of methods. We evaluate these two outputs separately using \emph{answer accuracy} (AA) and \emph{trace accuracy} (TA), respectively. In particular, a correct final answer does not necessarily imply a correct trace. The trace may include methods that are not reachable or omit methods required by the evaluation. Thus, evaluating both outputs allows us to identify cases that cannot be distinguished by considering the final answer alone. However, traces do not provide direct information about the internal reasoning of the model;~we restrict our analysis to errors that can be observed in the traces.

Using \benchmark, we evaluate two open-weight reasoning models, Gemma~4 and Qwen~3.6.
We first study how the generation parameters affect the two outputs, and then examine the errors found in the traces and how they relate to the final answers.
Specifically, we address the following research questions:

\begin{description}[leftmargin=*]
    \item[RQ1] How do reachability answers and traces vary across program configurations and distances?
    \item[RQ2] What observable errors occur in model-produced traces, and how are they associated with reachability answers?
\end{description}

Our work makes the following main contributions:
\begin{itemize}[leftmargin=*]
    \item A Java benchmark, \benchmark, consisting of 1,232 generated classes and 46,656 method-reachability questions, with ground truths and question labels validated by executing the generated classes;
    \item A procedure to generate \benchmark, which allows us to vary the call structure, the values controlling the execution of guarded calls, and the distance to the target method;
    \item An empirical analysis of Gemma~4 and Qwen~3.6 on reachable and unreachable questions across program configurations and distances, including an analysis of trace errors;
    \item All scripts and analyses are available in our replication package~\cite{reachabilityartifacts}.
\end{itemize}

\Cref{sec:background} presents background notions on reachability tasks.
\Cref{sec:benchmark-design} introduces the design of \benchmark, and \Cref{sec:experimental-setup} our experimental setup.
\Cref{sec:results} presents our results, which we discuss in \Cref{sec:discussion}.
\Cref{sec:threats} discusses threats to validity, \Cref{sec:related-work} the related work, and \Cref{sec:conclusion} concludes the paper.

 \section{Background}
\label{sec:background}

\subsection{Reachability in Software Engineering}

Reasoning about reachability is an important activity in software engineering. Erdos and Sneed include reachability among the questions developers need to answer when maintaining software~\cite{erdos1998partial}. Ko et al. found that developers ask reachability questions to understand program execution, often using a sequence of lower-level questions~\cite{ko2007information}. Sillito et al. also identified reachability questions among the more challenging questions asked during software evolution~\cite{sillito2006questions}.

LaToza and Myers studied reachability questions through developer observations and a survey~\cite{latoza2010developers}. They found that these questions are frequent and can be difficult and time-consuming to answer. These studies show that reachability matters in program understanding, debugging, and software change.

\subsection{Method Reachability and Execution Context}

Method reachability is about determining whether a target method can be reached from a source method through a sequence of method calls. A common approach for determining method reachability is to construct a call graph, where nodes represent methods and directed edges represent method calls. Given a source method and a target method, the target is reachable if there exists a path between the two methods in the call graph. Several techniques have been proposed for constructing call graphs by analyzing the relationships between program elements~\cite{grove2001framework,tip2000scalable}.

One way to determine method reachability is to consider all method calls in the program and check whether a path to the target exists. However, this may lead to considering calls that are never executed. For instance, a method call inside a conditional branch is not executed if the branch condition evaluates to false. Therefore, the presence of a call in the source code does not necessarily mean that the call can be executed. To determine whether the target can be reached, one also needs to consider the values on which the execution of these calls depends.

In particular, the execution of a program depends on the supplied arguments and the initial program state, which together constitute the execution context. For a deterministic program, the execution context determines the branches that are taken and the methods that are invoked. For example, consider a branch condition that depends on a parameter whose value is passed through several method calls. Determining whether the branch is taken requires considering the value passed to that parameter. As a result, the source method alone may not be sufficient to determine whether the target method is reachable. In this paper, we consider method reachability for a given execution context.

\Cref{sec:benchmark-design} describes how we represent the execution context in the generated instances and provide it to the model.

\section{\benchmark Design}
\label{sec:benchmark-design}

\begin{figure}[t]
\centering
\begin{tikzpicture}[rb diagram,
  pipeline card/.style={draw=rbRule, fill=white, line width=0.6pt,
    rounded corners=2pt, text width=1.48cm, minimum height=1.05cm,
    inner sep=3pt, align=center, font=\sffamily\scriptsize},
  pipeline dataset/.style={pipeline card, draw=modelblue!70,
    fill=modelblue!4, line width=0.8pt},
  pipeline link/.style={rb edge, rounded corners=2pt},
  pipeline reference/.style={pipeline link, dashed, draw=rbMuted}]

\node[rb heading, anchor=west, font=\sffamily\scriptsize\bfseries] at (-0.88,0.87) {(a) Construction algorithm};
\node[pipeline card] (tree) at (0,0)
  {\textbf{Method structure}\\[2pt]Names and call tree};
\node[pipeline card] (java) at (1.95,0)
  {\textbf{Java generation}\\[2pt]Values, calls and guards};
\node[pipeline card] (questions) at (3.9,0)
  {\textbf{Oracle + questions}\\[2pt]Calls, queries and labels};
\node[pipeline dataset] (dataset) at (5.85,0)
  {\textbf{Dataset}\\[2pt]Classes, questions and oracles};
\foreach \from/\to in {tree/java,java/questions,questions/dataset}
  \draw[pipeline link] (\from.east) -- (\to.west);

\node[rb heading, anchor=west, font=\sffamily\scriptsize\bfseries] at (-0.88,-1.1) {(b) Evaluation};
\node[pipeline dataset] (instance) at (0,-2.05)
  {\textbf{Dataset}\\[2pt]Class and question};
\node[pipeline card] (model) at (2.9,-2.05)
  {\textbf{LLM inference}\\[2pt]Answer and trace};
\node[pipeline card] (scoring) at (5.85,-2.05)
  {\textbf{Independent scoring}\\[2pt]Accuracy and trace errors};
\draw[pipeline link] (instance.east) -- (model.west);
\draw[pipeline link] (model.east) -- (scoring.west);
\draw[pipeline reference] (dataset.south) -- (scoring.north);
\node[rb annotation, font=\sffamily\tiny, anchor=east] at (5.78,-1.03)
  {Labels and oracle};
\end{tikzpicture}
\caption{Construction and evaluation of \benchmark. The algorithm produces the dataset; evaluation presents each instance to an LLM, then independently scores its answer and trace. The labels and executable-graph oracles are supplied directly to scoring.}
\Description{Two rows read from left to right. The construction algorithm generates a method tree, emits Java code, and constructs the oracle and questions, producing the final ReachabilityBench dataset. The lower row shows evaluation using a class and question, LLM inference, and independent scoring. A dashed arrow supplies the labels and executable-graph oracle directly to scoring.}
\label{fig:pipeline}
\end{figure}
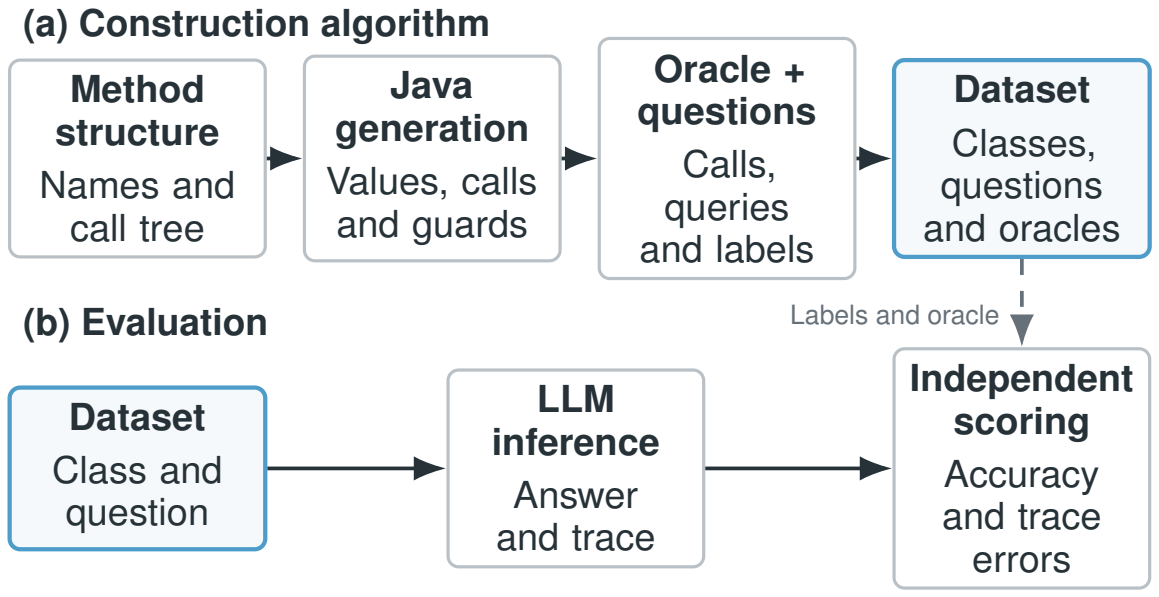

In this section, we describe \genalgo, the configurable algorithm that generated \benchmark, the final dataset. \genalgo controls the program structure, the values used to determine whether calls are executed, and the code presentation. \Cref{fig:pipeline}(a) provides an overview of the dataset construction and the evaluation of model responses. 

\genalgo generates entire Java classes, containing methods that call each other. These classes are then included in prompts that contain reachable and unreachable questions that the LLM should answer. \genalgo first generates a call graph of a specified size, where each method calls zero, one or two other methods. In a second step each method's body is populated with method calls, comments, and intructions reflecting the intended complexity of the task. This is converted to a complete java class. \genalgo then selects pairs of methods, determines their reachability, and generates the appropriate questions and oracle answers.

\Cref{tab:generation-parameters} shows the parameters that \genalgo uses to control data generation. Parameters regulate the difficulty of the reachability task along several aspects. The first is the \path{depth} of the exploration process the LLM should conduct to answer the reachability question. A second difficulty aspect is how large the LLM's context is, which can impact its performance \cite{liu2024lost, sovrano2025large}: the \path{class_size} parameter regulates this by increasing the number of existing method in the class. A third difficulty is reasoning over run-time values, which may involve back-tracking to fetch values, \path{n_if} and \path{n_params} regulate this aspect. Finally, the apparent complexity of the code (regardless of reasoning on runtime values) could have an impact, \path{n_vars}, \path{n_loops}, \path{n_comments} vary the apparent complexity, without affecting the effective complexity (they also have an impact on context size). We give the concrete parameter values we used to build \benchmark in Section~\ref{subsec:evaluation-set}.

\subsection{Task Instances and Execution Context}

Each generated instance consists of a Java class named \texttt{TheClass}. Given this class, a question specifies a source method $s$ and a target method $t$. The class contains all generated methods, including those that cannot be reached from $s$. The execution starts from a root method that takes no parameters and initializes local values. These values can then be passed to other methods during execution. A separate \texttt{Main} launcher calls the root method, thereby providing an entry point into the script.

We use the execution starting from the root to determine the execution context $e$, which provides the argument values required to answer the question. Let $R_e(s)$ denote the set of methods reachable from $s$ under the execution context $e$. The expected answer $y$ is \true{} if $t \in R_e(s)$, and \false{} otherwise. Note that the source method $s$ may differ from the root method. In this case, the arguments of $s$ are determined by the calls preceding its invocation.

To illustrate, consider the four-method example generated by our algorithm in \Cref{fig:background-example}. The \texttt{Main} launcher invokes the root method, which initializes \texttt{message} with the value 4. Consider the question in which \texttt{buildSessionToBuffer} is the source method (line 16), and the target is \texttt{sortJobForRequest} (line 8). The call to the target on line 18 is not reachable because of the guard on line 17: the supplied argument (\texttt{name}) is greater than $-5$. The only method reachable from \texttt{buildSessionToBuffer} is \texttt{clearNotificationFromUrl} since its call line 20 is unguarded ; its guarded call (line 12) is also not executed. Note that the root method (\texttt{copySessionFromFile}, present in the main) invokes \texttt{sortJobForRequest} through another call (line 5), but \texttt{sortJobForRequest} cannot be reached from the \texttt{buildSessionToBuffer} with the supplied argument values. Hence, the call from the root does not affect the answer to this question.

\begin{figure}[t]
\centering
\begin{minipage}{\columnwidth}
\footnotesize
\texttt{TheClass.java}
\begin{lstlisting}[language=java]
public class TheClass {
  public void copySessionFromFile() {
    long message = 4;
    buildSessionToBuffer(message);
    sortJobForRequest(message);
    if (true) { System.out.println("empty"); }
  }
  public void sortJobForRequest(long num) {
    if (num <= 13) { System.out.println(num); }
  }
  public void clearNotificationFromUrl(long size) {
    if (size <= -5) {
      buildSessionToBuffer(size);
    }
  }
  public void buildSessionToBuffer(long name) {
    if (name <= -5) {
      sortJobForRequest(name);
    }
    clearNotificationFromUrl(name);
  }
}
\end{lstlisting}
\texttt{Main.java}
\begin{lstlisting}[language=java]
public class Main {
  public static void main(String[] args) {
    new TheClass().copySessionFromFile();
  }
}
\end{lstlisting}
\end{minipage}
\caption{Complete four-method illustration produced by the construction algorithm. The root supplies the value 4. The method \texttt{sortJobForRequest} executes from the root but is not reachable from \texttt{buildSessionToBuffer}, whose visible call to it is disabled.}
\label{fig:background-example}
\end{figure}

\begin{table}[!b]
\centering
\caption{Generation parameters and values used in the evaluation.}
\label{tab:generation-parameters}
\footnotesize
\setlength{\tabcolsep}{3pt}
\begin{tabularx}{\columnwidth}{@{}>{\raggedright\arraybackslash}p{0.45\columnwidth}>{\raggedright\arraybackslash}X@{}}
\toprule
Parameter & Role and values \\
\midrule
\path{depths} & Magnitudes of query distances: $1,4,\ldots,25$. \\
\path{n_questions} & Questions per reachability group and distance, per configuration: 4. \\
\midrule
\path{class_size} & Number of methods: 100, 250, or 500. \\
\path{n_params} & Parameters per non-root method: 0, 1, or 2. \\
\path{n_if} & Condition blocks per method: 0, 1, 3, or 5. \\
\midrule
\path{n_vars} & Artificial local variables per method: 0, 1, or 2. They are not used as call arguments. \\
\path{n_loops} & Loops per method: 0, 1, or 2. They call no benchmark method. \\
\path{n_comment} & Non-semantic comment lines per method: 0 or 1. \\
{\scriptsize\path{helper_probability_total}} & Controls optional new call-argument variables; set to 0.2. \\
\bottomrule
\end{tabularx}
\end{table}

\subsection{Constructing the Method Structure}

We first generate a pool of exactly \path{class_size} distinct method names. Each name combines a verb, a noun, and a suffix sampled from three fixed lists defined in the generator. For example, \texttt{get}, \texttt{Data}, and \texttt{ById} produce \texttt{getDataById}. The names follow lowerCamelCase, and duplicate combinations are discarded until the pool is complete. These words provide recognizable Java identifiers without specifying the behavior of the generated methods.

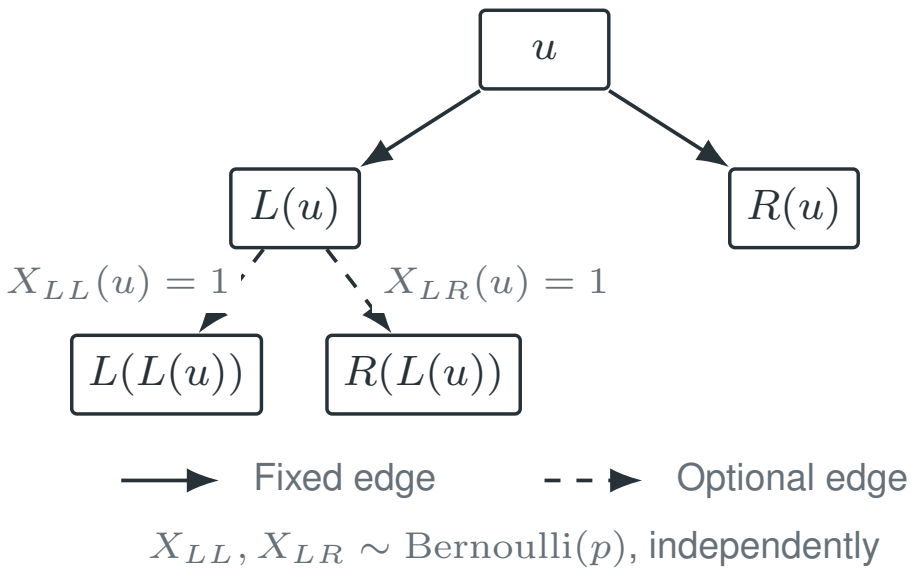
\begin{figure}[t]
\centering
\begin{tikzpicture}[rb diagram]
\node[rb method] (u) at (0,0) {$u$};
\node[rb method] (l) at (-1.65,-1.05) {$L(u)$};
\node[rb method] (r) at (1.65,-1.05) {$R(u)$};
\node[rb method, minimum width=1.25cm] (ll) at (-2.5,-2.15) {$L(L(u))$};
\node[rb method, minimum width=1.25cm] (lr) at (-0.8,-2.15) {$R(L(u))$};
\draw[rb edge] (u) -- (l);
\draw[rb edge] (u) -- (r);
\draw[rb optional edge] (l) -- (ll);
\draw[rb optional edge] (l) -- (lr);
\node[rb annotation, anchor=east] at (-2,-1.55) {$X_{LL}(u)=1$};
\node[rb annotation, anchor=west] at (-1.15,-1.55) {$X_{LR}(u)=1$};
\draw[rb edge] (-2.8,-2.85) -- (-2.15,-2.85);
\node[rb note, anchor=west] at (-2.05,-2.85) {Fixed edge};
\draw[rb optional edge] (0,-2.85) -- (0.65,-2.85);
\node[rb note, anchor=west] at (0.75,-2.85) {Optional edge};
\node[rb note] at (-0.2,-3.3) {$X_{LL},X_{LR}\sim\mathrm{Bernoulli}(p)$, independently};
\end{tikzpicture}
\caption{Local tree-expansion rule. Solid edges are added while method are available, and dashed edges are sampled independently with probability $p$. The right child and sampled grandchildren are then queued for further expansion.}
\Description{A node u has two fixed children. The left child has two optional children controlled by independent Bernoulli variables.}
\label{fig:local-tree-rule}
\end{figure}

This initial pool fixes the number of method nodes in a single rooted directed tree. \genalgo assigns one name to the root and places the root in a queue. For each node $u$ taken from the queue, it creates a left child $L(u)$ and then a right child $R(u)$, assigning one unused name to each new node. It next considers two additional children of $L(u)$, selected independently with probability $p=0.65$:
\[
    X_{LL}(u),X_{LR}(u)\sim\mathrm{Bernoulli}(p).
\]
The right child and each selected grandchild are added to the queue. Each addition consumes one name from the initial pool, and \genalgo stops as soon as the pool is exhausted. The final expansion can therefore be truncated, but the completed tree contains exactly \path{class_size} methods. Figure~\ref{fig:local-tree-rule} illustrates this construction rule.

All tree edges are made executable under the recorded execution context. A source method therefore reaches its own subtree. These subtrees can contain different numbers of methods; a trace for an unreachable query must cover the selected source's entire subtree. For a source below the root, an ancestor or a method in another branch lies outside this subtree and can serve as an unreachable target.

\subsection{Generating Methods and Propagating Values}

Given the generated tree, we construct a Java method for each node. All methods are public instance methods returning \texttt{void}. The root method has no parameters, whereas the remaining methods have the number of parameters specified by \path{n_params}. The parameter types of the root's children are sampled from \texttt{int}, \texttt{long}, \texttt{boolean}, \texttt{float}, and \texttt{double}. For descendants, each parameter type is sampled from the types in the parent's parameter list.

For each edge in the tree, the caller must provide arguments with the types required by the callee. To do so, \genalgo can reuse an existing parameter or argument variable of a compatible type. If no compatible value is available, a new local variable is introduced. In the maintained implementation, the parameter \path{helper_probability_total} determines whether an additional variable is generated when a compatible value already exists. However, when no compatible value exists, a new variable is always generated.

Before constructing the body of a callee, the algorithm records the concrete value assigned to each of its parameters. The root method initializes the values passed to its children, and subsequent methods can introduce additional values. As a result, a condition in a method may depend on a value initialized several calls earlier.

The parameter \path{n_vars} controls the number of additional artificial local declarations. These variables are not used as call arguments and do not influence the execution of benchmark methods. However, the variables required for passing arguments are generated independently of \path{n_vars}, and their values may determine whether guarded calls are executed. Thus, setting \path{n_vars}=0 does not eliminate the declarations required for execution. For instance, the root method in Figure~\ref{fig:background-example} initializes a value that is subsequently used to evaluate a condition.

\subsection{Adding Conditions, Comments, and Loops}

For each method, the parameter \mbox{\texttt{n\_if}} specifies the number of condition blocks to generate. When \mbox{\texttt{n\_if}$=0$}, the calls corresponding to tree edges are generated without guards. When \mbox{\texttt{n\_if}$>0$}, these calls can be placed directly in the method body or inside an \texttt{if} block. In the latter case, the condition is constructed such that it evaluates to true for the recorded argument values.

The algorithm can also use a condition block that has not been assigned to an executable call to introduce calls that will not be executed. To generate such a block, we select existing methods whose parameter types are compatible with the arguments available in the caller. The selected methods must be different from the caller and its direct executable callees. We then place the calls inside a condition that evaluates to false. These calls appear in the generated code, but they are not included in the executable graph. In particular, they may connect different branches of the tree or refer to an ancestor without introducing additional executable calls.

To construct the conditions, \genalgo uses equality and inequality comparisons for Boolean values, and numeric comparisons for numeric values. The comparison thresholds are selected such that the conditions produce the required Boolean results. If no suitable variable is available, the algorithm generates a condition using the literal \texttt{true} or \texttt{false}. Although the construction uses random selections, the generated program has a fixed execution for the recorded values.

We also introduce artificial code elements using the parameters \path{n_comment} and \path{n_loops}. These parameters modify the presentation of the generated code without changing method reachability. The parameter \path{n_comment} specifies the number of comment lines inserted above each method body. The comments contain generated Lorem Ipsum text and are not related to the behavior of the methods.
The parameter \path{n_loops} specifies the number of \texttt{for} or \texttt{while} blocks inserted into each method. Each loop prints a counter for one to five iterations and does not invoke any benchmark method. After generating the condition and loop blocks, the algorithm shuffles their order within each method.

Finally, method declarations are also shuffled within the class. Hence, the order of method declarations does not reveal the structure of the generated tree. The order of calls within a method is determined by their positions in the resulting code.

 We therefore distinguish the configurations according to the number of condition blocks. We refer to cases with \mbox{\texttt{n\_if}$=0$} as unguarded cases, and to cases with \mbox{\texttt{n\_if}$>0$} as condition-aware cases. Note that condition-aware cases may also contain calls corresponding to tree edges that are not placed inside guards.

\subsection{Constructing the Oracle and Selecting Questions}

During method generation, \genalgo records the executable callees of each method in the order in which their calls appear. The recorded calls include unguarded calls and calls within conditional blocks evaluated to true. Calls behind false conditions are excluded. We use this information to construct the executable graph $G_{\mathit{exec}}=(V,E_{\mathit{exec}})$, where $V$ represents the generated methods and $E_{\mathit{exec}}$ represents the executable calls. The recorded order is also used for the reference exploration of the graph.

Given the executable graph, \genalgo performs a source-first depth-first exploration from candidate source methods to select question targets. For a reachable question, the target is a method encountered during the exploration from the source. For an unreachable question, the target is selected from the methods outside the complete reachable region $R_e(s)$. In both cases, the source and target refer to methods declared in the generated class.

To control the selection of questions, we define a signed generation distance $d$ based on the reference exploration. For a reachable question, $d$ is the position of the target in the depth-first exploration, where the source has position zero. For an unreachable question, the distance is defined as $d=-(|R_e(s)|-1)$: its magnitude is the number of reachable methods other than the source.

Note that the generation distance does not represent the shortest path between the source and target methods. We use this distance for sampling and grouping questions, rather than for specifying the order in which methods must be explored. In particular, a valid trace for a reachable question is not restricted to a path of length $d$ or to the reference exploration order. For an unreachable question, the trace must cover the complete region reachable from the source.

The parameter \path{depths} specifies the distances from which questions are sampled, and \path{n_questions} specifies the number of questions required for each polarity at each distance. If the generated class does not contain enough candidate questions to satisfy the requirements, the algorithm generates additional classes. This process continues until we reach our quota.

For each generated case, the evaluated archive stores the Java code, the method inventory, the questions, and the execution tree. The generation parameters are stored separately for each configuration. We reconstruct $G_{\mathit{exec}}$ using the stored execution tree. The archive also contains historical chain files, which are not used for constructing the oracle. In particular, these files do not impose an exploration order on the model.

\subsection{Prompt Context}
\label{subsec:prompt-design}

To evaluate a model on a generated question, we provide a prompt containing the complete Java class and the methods to be analyzed. The prompt consists of a system message and a user message. The system message describes executable reachability, specifies the required JSON output, and provides the complete class. The user message identifies the source and target methods and asks whether the source invokes the target, either directly or indirectly.

We instruct the model to produce a JSON object with two fields. The first field, \texttt{final\_answer}, contains either \texttt{"True"} or \texttt{"False"}. The second field, \texttt{trace}, contains the methods explored by the model. Although the prompt requests the methods in execution order, our evaluation accepts any exploration that satisfies the rules defined in Section~\ref{subsec:scoring}.

The prompt also provides a separate \texttt{Main} launcher that creates an instance of \texttt{TheClass} and invokes the root method without arguments. We use this launcher to specify the entry point of the execution, but do not include it in the oracle graph.

The prompt states that the program represents a concrete execution, for which the relevant argument values and condition outcomes can be determined statically. No external inputs are assumed. To answer the question, the model must follow the values initialized at the entry point and propagated through method calls, and use these values to determine the outcome of conditions, branches, and loops.

\section{Experimental Setup}
\label{sec:experimental-setup}

\subsection{Evaluation Set}
\label{subsec:evaluation-set}

\benchmark consists of 46,656 questions generated from 1,232 Java classes.

To generate the dataset, we vary \path{class_size} over $\{100,250,500\}$, \path{n_comment} over $\{0,1\}$, and \path{n_vars}, \path{n_loops}, and \path{n_params} over $\{0,1,2\}$. Together with the four values of \path{n_if}, this results in 648 configurations, with an equal number of questions across configurations. We use the distances $\{1,4,7,10,13,16,19,22,25\}$, specified through \path{depths}, and set \path{n_questions}=4 for each polarity and distance in every configuration. For each case, we store the Java code, questions, method inventory, and execution tree.  

\subsubsection{Independent Validation}
\label{subsec:oracle-validation}

To check the correctness of the oracle, we compiled and instrumented all classes in the final \benchmark dataset, then executed each using its corresponding \texttt{Main} launcher. The instrumentation recorded method entries and exits, parent invocations, and argument values. We used this information to compare the observed method calls and reachable region with the reconstructed executable graph, and to check the labels of all questions against the concrete execution.

All observed invocations agreed with the executable edges and regions, and all 46,656 question labels agreed with the execution results.

\subsection{Models and Inference}
\label{subsec:model-configurations}

We evaluated two models, \texttt{google/gemma-4-26B-A4B-it} and \texttt{Qwen/Qwen3.6-35B-A3B}, referred to as Gemma and Qwen, respectively~\cite{google2026gemma4,qwen2026qwen36}. We performed our experiments on
a supercomputer using a vLLM endpoint~\cite{kwon2023vllm}. Both models use BF16 activations, FP8 quantization, a context limit of 262,144 tokens, and tensor parallelism of one. We use the \texttt{gemma4} reasoning parser for Gemma and the \texttt{qwen3} reasoning parser for Qwen. For each question, we request one response with a reasoning budget of 32,768 tokens and a final-answer budget of 2,048 tokens. Early runs of the experiments showed that smaller reasoning budgets increased the non-response rate.
 
\subsection{Response Parsing and Metrics}
\label{subsec:parsing}
\label{subsec:scoring}
\label{subsec:statistical-analysis}

We parse the model responses by selecting the last valid JSON object, accepting Boolean values and their string representations, as well as traces represented as lists or serialized lists. When no answer can be recovered, we report \texttt{NO\_RESPONSE}. We do not repair, reorder, or complete method names; we evaluate the answer and trace as returned by the model using the executable-graph oracle. We include \texttt{NO\_RESPONSE} cases in both accuracy measures.

In the prompt, we ask the model to return the methods reached from the source in execution order, including the target when it is reachable. For evaluation, we use the returned trace as a reported exploration of the executable graph. This is closer to navigating between methods: the exploration can return to a previously visited method to follow another call, so the listed methods do not need to follow the exact execution order.

\begin{figure}[t]
\centering
\begin{tikzpicture}[rb diagram,
  call/.style={rb edge, line width=0.9pt},
  guarded true/.style={call, densely dotted, line width=1.1pt},
  guarded false/.style={call, dashed, draw=modelorange}]
\node[rb method] (r) at (0,0) {R};
\node[rb method] (a) at (-1.55,-0.9) {A};
\node[rb method] (e) at (1.8,-1.8) {E};
\node[rb method] (b) at (-2.55,-1.8) {B};
\node[rb method] (c) at (-0.55,-1.8) {C};
\node[rb method] (d) at (-2.55,-2.7) {D};
\node[rb method] (f) at (1.8,-2.7) {F};
\draw[call] (r) -- (a);
\draw[call] (r) -- (e);
\draw[call] (a) -- (b);
\draw[guarded true] (a) -- (c);
\draw[guarded true] (b) -- (d);
\draw[guarded false] (c) -- (e);
\draw[call] (e) -- (f);
\begin{scope}[font=\sffamily\scriptsize]
  \draw[call] (-3.1,-3.25) -- (-2.45,-3.25) node[right, text=rbInk] {unguarded};
  \draw[guarded true] (-0.9,-3.25) -- (-0.25,-3.25) node[right, text=rbInk] {guard true};
  \draw[guarded false] (1.25,-3.25) -- (1.9,-3.25) node[right, text=rbInk] {guard false};
\end{scope}
\node[rb query, text width=6.35cm, anchor=north] at (0,-3.55)
  {\textbf{Reachable:} A $\rightarrow$ D\quad Valid trace: $\langle$A, B, D$\rangle$\\
   \textbf{Unreachable:} A $\not\rightarrow$ F\quad Valid trace: $\langle$A, B, D, C$\rangle$};
\end{tikzpicture}
\caption{Example calls and traces for two reachability questions. R is the execution root; both questions use A as their source. Solid calls are unguarded, dotted calls are guarded and executable, and the dashed call is guarded and not executable. E and F execute from R but are not reachable from A.}
\Description{A call graph with root R and executable edges R to A and E, A to B and C, B to D, and E to F. Calls A to C and B to D have true guards. A false-guarded call goes from C to E. From A, D is reachable but F is not.}
\label{fig:canonical-traversal}
\end{figure}
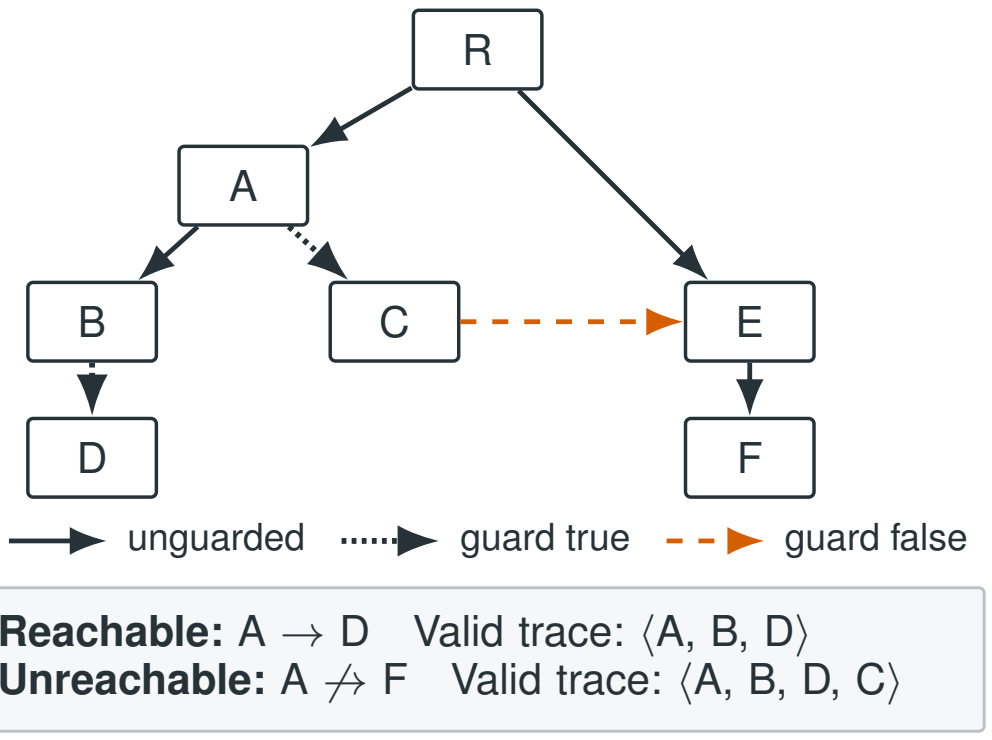

For a returned trace $X=\langle x_0,\ldots,x_n\rangle$, we require $x_0$ to be the source $s$ and each method to appear at most once. Each subsequent method must be called through an executable edge from a method listed earlier in the trace, but not necessarily from the immediately preceding method:
\[
    \forall i>0,\quad \exists j<i:\ (x_j,x_i)\in E_{\mathit{exec}}.
\]
For instance, in Figure~\ref{fig:canonical-traversal}, $\langle$A, B, D, C$\rangle$ satisfies this requirement: C can follow D because A appears earlier and calls C. In contrast, $\langle$A, C, D$\rangle$ does not: D is reachable from A through B, but B is missing from the trace.

The trace must also provide evidence for the expected reachability result. For a reachable question, finding an executable path to the target is sufficient, so the trace must end at $t$; it can also include other methods explored before the target. For an unreachable question, our evaluation requires the trace to cover the whole reachable region $R_e(s)$ and exclude all other methods. This checks that the reported exploration has considered every reachable method that could lead to the target. In Figure~\ref{fig:canonical-traversal}, D is reachable from A, while F is not, since the call from C to E is guarded by a false condition.

\section{Results}
\label{sec:results}

\subsection{\researchq{1}: Answer and Trace Correctness Across Configurations}
\label{subsec:results-rq1}

We start by analyzing the overall results; we then compare performance on subsets of the data: reachable vs unreachable methods; presence of conditionals and parameters; depths; context size; and apparent complexity (loops, variables, comments).

\subsubsection{Overview}

Table~\ref{tab:overall} summarizes the overall results for both models. Qwen correctly answers 89.66\% of the questions, while producing valid traces for only 69.23\%. Similarly, Gemma achieves 85.78\% answer accuracy (AA), but only 57.51\% trace accuracy (TA). As such, there is a large difference between AA and TA. When considering both outputs together, 20.43\% of Qwen responses and 28.27\% of Gemma responses provide a correct answer without a valid trace.

\begin{table}[!ht]
\centering
\caption{Answer and trace accuracy (\%) for both models.}
\label{tab:overall}
\scriptsize
\setlength{\tabcolsep}{2pt}
\begin{tabular}{lrrrrrrr}
\toprule
 & & \multicolumn{3}{c}{Qwen} & \multicolumn{3}{c}{Gemma} \\
\cmidrule(lr){3-5}\cmidrule(lr){6-8}
Question group & $N$ & Answer & Trace & NR & Answer & Trace & NR \\
\midrule
All questions & 46,656 & 89.66 & 69.23 & 0.20 & 85.78 & 57.51 & 1.55 \\
\quad Reachable & 23,328 & 94.20 & 87.26 & 0.07 & 87.02 & 75.26 & 1.08 \\
\quad Unreachable & 23,328 & 85.12 & 51.20 & 0.33 & 84.53 & 39.76 & 2.02 \\
\midrule
Unguarded & 11,664 & 99.47 & 96.75 & 0.00 & 97.01 & 83.99 & 0.57 \\
\quad Reachable & 5,832 & 98.95 & 98.63 & 0.00 & 95.16 & 88.73 & 0.53 \\
\quad Unreachable & 5,832 & 99.98 & 94.87 & 0.00 & 98.85 & 79.25 & 0.62 \\
\midrule
Condition-aware & 34,992 & 86.39 & 60.05 & 0.27 & 82.03 & 48.68 & 1.87 \\
\quad Reachable & 17,496 & 92.62 & 83.46 & 0.10 & 84.30 & 70.76 & 1.26 \\
\quad Unreachable & 17,496 & 80.16 & 36.64 & 0.45 & 79.76 & 26.59 & 2.49 \\
\bottomrule
\end{tabular}

\end{table}

\begin{table}[t]
\centering
\caption{Answer and trace accuracy for condition-aware questions.}
\label{tab:factors}
\scriptsize
\setlength{\tabcolsep}{2pt}
\begin{tabular}{lllrrrr}
\toprule
 & & & \multicolumn{2}{c}{Qwen} & \multicolumn{2}{c}{Gemma} \\
\cmidrule(lr){4-5}\cmidrule(lr){6-7}
Factor & Levels & Target & Answer & Trace & Answer & Trace \\
\midrule
\path{n_if} & $1\rightarrow5$ & Reach. & $-7.32$ & $-21.07$ & $-11.88$ & $-23.56$ \\
 &  & Unreach. & $-19.26$ & $-15.84$ & $-19.82$ & $-16.91$ \\
\addlinespace[2pt]
\path{n_params} & $0\rightarrow2$ & Reach. & $-4.73$ & $-20.20$ & $-2.43$ & $-9.48$ \\
 &  & Unreach. & $-31.10$ & $-80.61$ & $-30.56$ & $-54.85$ \\
\addlinespace[2pt]
\path{class_size} & $100\rightarrow500$ & Reach. & $-10.07$ & $-6.58$ & $-28.05$ & $-19.36$ \\
 &  & Unreach. & $+16.38$ & $-5.62$ & $+18.24$ & $-15.28$ \\
\addlinespace[2pt]
\path{n_comment} & $0\rightarrow1$ & Reach. & $-1.65$ & $-1.27$ & $-0.87$ & $-0.26$ \\
 &  & Unreach. & $+1.15$ & $-1.26$ & $+0.77$ & $+0.45$ \\
\addlinespace[2pt]
\path{n_vars} & $0\rightarrow2$ & Reach. & $-0.05$ & $-0.77$ & $-3.62$ & $-4.20$ \\
 &  & Unreach. & $+0.38$ & $+0.02$ & $-1.46$ & $-1.23$ \\
\addlinespace[2pt]
\path{n_loops} & $0\rightarrow2$ & Reach. & $-2.13$ & $-2.67$ & $-5.78$ & $-5.09$ \\
 &  & Unreach. & $+1.37$ & $-1.97$ & $+0.43$ & $-4.27$ \\
\addlinespace[2pt]
$|d|$ & $1\rightarrow25$ & Reach. & $-12.04$ & $-25.67$ & $-20.06$ & $-35.39$ \\
 &  & Unreach. & $-5.14$ & $-30.71$ & $-7.10$ & $-38.79$ \\
\bottomrule
\end{tabular}
\end{table}

\subsubsection{Reachable and Unreachable Methods}

We examine the results for reachable and unreachable questions separately.

For reachable questions, Qwen achieves 94.20\% AA and 87.26\% TA, compared to 87.02\% and 75.26\% for Gemma. For unreachable questions, Qwen achieves 85.12\% AA, but only 51.20\% TA. Similarly, Gemma achieves 84.53\% AA and 39.76\% TA. As we can see, the difference between AA and TA is much larger for questions when the methods are not reachable (4 to 5 times larger).  

\subsubsection{Conditionals}
We contrast unguarded questions (\path{n_if} = 0) with condition-aware questions (\path{n_if} $ > 0$). For unguarded questions, performance is substantially higher. Qwen achieves 99.47\% AA and 96.75\% TA, compared to 97.01\% and 83.99\% for Gemma. For condition-aware questions, AA is lower than the general results (Qwen: 86.39\%; Gemma: 82.03\%), while TA is lower still (60.05\% and 48.68\%, respectively).

\paragraph{Conditionals vs reachability}
We next examine reachable and unreachable questions separately within the unguarded and condition-aware groups.

For unguarded reachable questions, Qwen achieves 98.63\% TA without guards (\path{n_if} = 0), compared to 83.46\% for condition-aware reachable questions (\path{n_if} > 0). Similarly, Gemma achieves 88.73\% and 70.76\%, respectively. 

For unreachable questions, Qwen achieves 94.87\% TA without guards, compared to 79.25\% for Gemma. With conditions, these values decrease substantially, to 36.64\% and 26.59\%, respectively (less than half of the reachable case).

In all cases, increasing the number of conditions decreases TA.
In the reachable case, when \path{n_if} increases from one to five, the TA decreases from 94.22\% to 73.15\% for Qwen and from 83.04\% to 59.48\% for Gemma. In the unreachable case, increasing \path{n_if} from one to five reduces TA from 45.44\% to 29.60\% for Qwen and from 36.23\% to 19.32\% for Gemma.

\paragraph{Conditionals vs parameters}
Next, we examine the number of parameters together with the number of condition blocks. Table~\ref{tab:factors} shows the results for different configurations. 

For questions without guards, increasing \path{n_params} from zero to two has little to moderate effects on TA. For reachable questions, we observe a small decrease for Qwen, and a small increase for Gemma.  For unreachable questions, increasing \path{n_params} from zero to two results in a decrease of 1.95\% for Qwen and 5.86\% Gemma. 

At the other end of the scale (\path{n_if}=5), increasing \path{n_params} has a much larger impact. For reachable questions, the TA decreases from 93.36\% to 60.65\% for Qwen and from 71.35\% to 51.59\% for Gemma. For unreachable questions, the effect is even more drastic: Qwen's TA decreases from 81.02\% to 2.21\%, while Gemma's decreases from 52.31\% to 1.54\%. Note that, in those more difficult cases, the AA is 56.33\% for Qwen and 53.70\% for Gemma: while this may appear relatively high, note that \emph{this is barely above random chance (50\%)}. 

These results show that the combination of conditions and parameters has a large impact on TA, particularly for unreachable questions.

\subsubsection{Distance}

For unguarded questions, TA also decreases between the shortest and longest distances. From $+1$ to $+25$, it falls from 99.85\% to 97.53\% for Qwen and from 95.68\% to 87.96\% for Gemma. From $-1$ to $-25$, the decrease is larger: from 98.92\% to 84.72\% for Qwen and from 95.22\% to 65.12\% for Gemma.

We next examine condition-aware questions at different distances. For reachable questions, increasing the distance from $+1$ to $+25$ decreases AA from 99.74\% to 87.71\% for Qwen and from 97.07\% to 77.01\% for Gemma. TA falls from 99.69\% to 74.02\% for Qwen and from 93.52\% to 58.13\% for Gemma. At distance $+25$, TA is below the condition-aware reachable averages (Qwen: 83.46\%; Gemma: 70.76\%).

For unreachable questions, increasing the distance from $-1$ to $-25$ decreases AA from 84.16\% to 79.01\% for Qwen and from 84.52\% to 77.42\% for Gemma. The decline in TA is larger: from 57.10\% to 26.39\% for Qwen and from 53.65\% to 14.87\% for Gemma. At distance $-25$, both models are far below their condition-aware unreachable averages (Qwen: 36.64\%; Gemma: 26.59\%). For these questions, the distance reflects the reachable region's size. The decline in TA reflects both the difficulty of identifying reachable methods and the need to report them all.

\subsubsection{Class Size}
\label{subsubsec:rq1-class-size}

For reachable condition-aware questions, increasing \path{class_size} from 100 to 500 decreases AA from 97.21\% to 87.14\% for Qwen and from 96.79\% to 68.74\% for Gemma. TA also decreases (Qwen: 86.52\% to 79.94\%; Gemma: 79.10\% to 59.74\%).

For unreachable condition-aware questions, the pattern differs. As \path{class_size} increases from 100 to 500, AA \emph{rises} from 71.64\% to 88.01\% for Qwen and from 70.58\% to 88.82\% for Gemma. TA, however, falls from 39.16\% to 33.54\% for Qwen and from 34.24\% to 18.96\% for Gemma. This result is counterintuitive; in \researchq{2} (Section~\ref{subsubsec:rq2-guard-size}), we find possible explanations for this pattern.

\subsubsection{Comments, Artificial Variables, and Loops}

For reachable condition-aware questions, adding comments decreases TA by 1.27\% for Qwen and 0.26\% for Gemma. Increasing \path{n_vars} from zero to two decreases TA by 0.77\% for Qwen and 4.20\% for Gemma. For \path{n_loops}, the corresponding decreases are 2.67 and 5.09\%. Table~\ref{tab:factors} also shows lower AA for these configurations.

For unreachable condition-aware questions, the TA differences for comments and artificial variables are less than 1.3 \% for both models. Increasing \path{n_loops} from zero to two decreases TA by 1.97\% for Qwen and 4.27\% for Gemma. AA instead increases by 1.37\% for Qwen and 0.43\% for Gemma.

These results indicate that comments, artificial variables, and loops have a considerably smaller impact on TA than the combination of conditions and parameters.

\summary{\textbf{Answer to \researchq{1}.} Overall, AA is higher than TA, especially for unreachable questions. Conditions and parameters are associated with the largest declines in TA. Increasing the distance also substantially decreases accuracy, particularly for traces. Results for class size are mixed, while other parameters have a smaller impact.
}

\subsection{\researchq{2}: Trace Errors and Reachability Answers}
\label{subsec:results-rq2}

RQ1 shows a large gap between AA and TA for unreachable questions. For condition-aware questions, this gap grows with class size. We examine the traces to identify errors and how they relate to the answers.

\subsubsection{Overview}

A correct answer can come with an invalid trace. Some traces omit reachable methods; others include methods outside the reachable region. Errors involving a guard with a call that can reach the target are strongly associated with incorrect answers. We examine these errors, their relation to class size, and where they occur in the call graph.

\subsubsection{Methods Included and Omitted from Traces}

For an unreachable question, a valid trace must start at the source and list each reachable method exactly once. It must exclude other methods. Each method after the source must also have an executable call from an earlier listed method (Section~\ref{subsec:scoring}). A trace can fail by omitting reachable methods, including outside methods, or both. For instance, consider the unreachable question in Figure~\ref{fig:canonical-traversal}. The trace $\langle$A, B, C$\rangle$ omits D, while $\langle$A, B, D, C, E$\rangle$ includes E, which is not reachable from A.

For unreachable condition-aware questions, 44.00\% of Qwen responses and 47.63\% of Gemma responses include at least one outside method. On average, Qwen traces omit 35.68\% of reachable methods; Gemma traces omit 39.05\%.

These errors also occur when the answer correctly says that the target is unreachable. Among these responses, 54.30\% of Qwen traces and 66.66\% of Gemma traces are invalid. On average, they omit 26.64\% and 29.94\% of reachable methods, respectively. They also include at least one outside method in 30.67\% and 37.48\% of cases. A correct answer does not guarantee a complete trace of the reachable region; far from it.

A trace can also list a reachable method without an executable call from an earlier entry. The method belongs to the reachable region, but the trace does not show how it is reached. For instance, in Figure~\ref{fig:canonical-traversal}, D is reachable from A, but the trace $\langle$A, C, D$\rangle$ omits B, the caller of D. Across reachable and unreachable condition-aware questions, at least one such step occurs in 9.58\% of Qwen and 10.56\% of Gemma traces.

\begin{table}[t]
\centering
\caption{Guard-error ratios by class size and reachability.}
\label{tab:context-bias}
\footnotesize
\setlength{\tabcolsep}{3pt}
\begin{tabular}{rrrrr}
\toprule
 & \multicolumn{2}{c}{\shortstack{Guard errors /\\exposed guards (\%)}} & \multicolumn{2}{c}{\shortstack{Target-reaching errors /\\all guard errors (\%)}} \\
\cmidrule(lr){2-3}\cmidrule(lr){4-5}
\path{class_size} & Qwen & Gemma & Qwen & Gemma \\
\midrule
\multicolumn{5}{l}{\textit{Unreachable}} \\
100 & 5.45 & 5.40 & 31.56 & 29.09 \\
250 & 6.17 & 6.07 & 18.38 & 15.61 \\
500 & 6.46 & 6.08 & 10.15 & 7.29 \\
\midrule
\multicolumn{5}{l}{\textit{Reachable}} \\
100 & 1.57 & 1.24 & 63.70 & 53.31 \\
250 & 1.73 & 1.53 & 46.79 & 36.99 \\
500 & 1.81 & 2.30 & 31.90 & 15.71 \\
\midrule
\multicolumn{5}{l}{\textit{All questions}} \\
100 & 3.96 & 3.40 & 36.44 & 33.35 \\
250 & 4.38 & 3.96 & 22.92 & 19.47 \\
500 & 4.52 & 4.21 & 13.77 & 9.56 \\
\bottomrule
\end{tabular}
\end{table}

\subsubsection{False-Guard Errors (FGEs) and Reachability Answers}
\label{subsubsec:rq2-guard-size}

We next examine one way a trace can list a method without an executable call from an earlier entry: the method may be called behind a false guard. We call this a  \emph{false-guard error} (FGE) when it can be attributed to a unique guard. The evaluator compares the Java source with the executable graph and attributes the entry to a guard when exactly one such guard in the previously listed methods contains a call to it. If several guards could explain the entry, the attribution is ambiguous and we exclude the response from this analysis. For instance, in Figure~\ref{fig:canonical-traversal}, if the trace is $\langle$A, C, E$\rangle$, the error is attributed to the false guard on the call from C to E.

We compare answers for unreachable condition-aware questions with and without a particular type of FGE. A \emph{target-reaching guard error} (TRGE) is when a guard contains at least one call whose callee can reach the target through executable calls. For instance, for the ``A to F'' question in Figure~\ref{fig:canonical-traversal}, the FGE on the call from C to E is target-reaching, since E can reach F. Following this false-guarded call would therefore make the target appear reachable. The call whose callee reaches the target may differ from the one named in the trace. 

Among responses with at least one TRGE, 91.68\% of Qwen responses (2,083/2,272) and 92.13\% of Gemma responses (1,757/1,907) incorrectly say that the target is reachable. Among responses without such an error, the rates are 0.39\% for Qwen (50/12,704) and 1.24\% for Gemma (160/12,923). This second group also includes responses with no attributed FGE.

For reachable condition-aware questions, the same association favors the correct answer: among responses with at least one TRGE, 96.78\% of Qwen responses (991/1,024) and 95.20\% of Gemma responses (892/937) say that the target is reachable, compared with 93.26\% (14,665/15,725) and 84.97\% (13,270/15,617), respectively, among responses without a TRGE. Thus, an apparent tendency toward a reachable answer can coincide with a correct answer even when the trace contains a TRGE.  

\subsubsection{False-Guard Errors (FGEs) and Class size}

We use this association to revisit the class-size result in RQ1 (Section~\ref{subsubsec:rq1-class-size}): for unreachable questions, AA increases with class size, while TA decreases. We compare the rate of FGEs with the share of these errors that are TRGEs.

We measure the error rate per exposed guard. An exposed guard is an \texttt{if} block that controls a call in a method named in the trace. Each distinct guard is counted once per traced method. This estimates exposure from the trace; it does not count guards evaluated during execution.

For unreachable condition-aware questions, Table~\ref{tab:context-bias} shows that errors per exposed guard increase as \path{class_size} grows from 100 to 500. The rate rises from 5.45\% (3,894/71,462) to 6.46\% (4,197/65,002) for Qwen and from 5.40\% (3,829/70,954) to 6.08\% (3,786/62,267) for Gemma. Over the same range, the share of TRGEs among attributed guard errors falls from 31.56\% (1,229/3,894) to 10.15\% (426/4,197) for Qwen and from 29.09\% (1,114/3,829) to 7.29\% (276/3,786) for Gemma.

\subsubsection{Value-Origin Distance and Guard Depth}

RQ1 also shows lower TA as parameters are added and as the distance increases. We now examine a different distance: the number of method boundaries between a guard and the declaration of its tested value. We ask whether this distance is larger for guards with attributed errors.

The evaluator traces each guard's tested variable through executable call arguments to its local declaration. We exclude literal conditions and variables with unresolved or ambiguous origins. We also exclude traces with ambiguous guard attribution. Across reachable and unreachable condition-aware questions, at \path{n_params}=1 the mean distance is 5.24 method boundaries for Qwen guards with an error and 3.54 for guards without one. For Gemma, the means are 5.48 and 3.54. At \path{n_params}=2, the means are 6.01 and 4.42 for Qwen and 6.27 and 4.45 for Gemma, respectively. Guards with errors have larger mean distances in both configurations.

These guards may also appear deeper in the call graph. We measure depth as the number of executable call edges from the root of a method's graph component. We exclude methods without traces with ambiguous guard attribution. Qwen's mean depth is 7.56 for guards with an error and 6.47 for guards without one. For Gemma, the means are 7.81 and 6.56.

So guards with errors are farther from the value origin and deeper in the call graph on average.   

\summary{\textbf{Answer to \researchq{2}.} For unreachable questions, a correct answer often comes with an invalid trace. Incorrect answers are strongly associated with TRGEs. As class size increases, these errors make up a smaller share of guard errors, while errors per exposed guard increase. This pattern may help explain the RQ1 result. Guards with errors also have greater mean value-origin distance and call-graph depth.}

\section{Discussion}
\label{sec:discussion}

\subsection{Right for the Wrong Reason? Answer vs Trace Accuracy}

Measuring answers and traces separately helps distinguish a correct decision from a correct reported exploration.
AA exceeds TA by 20.43 percentage points for Qwen and 28.27 points for Gemma. A correct answer therefore does not guarantee a correct trace. For unreachable condition-aware questions, 54.30\% of Qwen traces and 66.66\% of Gemma traces are invalid even when the answer is correct. Models may correctly say that the target is unreachable but omit reachable methods or list methods outside the executable region.

Evaluating the answer alone would miss these errors. They are common: for correct answers to unreachable condition-aware questions, Qwen traces omit 26.64\% of reachable methods on average, and 30.67\% include an outside method. For Gemma, the values are 29.94\% and 37.48\%. Furthermore, the answer is binary: a random guess has a 50\% chance of being correct. Being ``right for the wrong reason'' is easy.

Trace requirements also differ across questions. For reachable questions, a valid trace can end when it reaches the target. For unreachable ones, it must cover the entire reachable region. This difference may partly explain the lower TA and the larger gap between AA and TA on unreachable questions. It is also easier to obtain a correct answer with an incomplete exploration for an unreachable target: a model that ``gives up'' and answers that the target is unreachable will be right for these questions. While we do not know whether the models follow this strategy, it is important to keep this in mind when interpreting the results, particularly since models omit many methods in unreachable condition aware questions (35 to 40\%).

This distinction also matters for practical scenarios such as code navigation or impact analysis. An LLM-based tool could correctly report that a target is unreachable while displaying an incomplete list of reachable methods. Checking the trace separately would expose errors hidden by the correct answer.

\subsection{What the Models Struggle With}

Overall, our results suggest that the models struggle with conditionals, with other parameters (distance, size, parameters) contributing. With conditions, the models must determine whether a visible call can execute. This can require following values passed through several methods. The results suggest that these steps are difficult. 

For unreachable questions, Qwen and Gemma's TA on questions with conditionals drop almost 2/3rds (Qwen: 94.87\% to 36.64\%; Gemma: 79.25\% to 26.59\%). The effect is even stronger in the hardest setting (\path{n_if}=5; \path{n_params}=2): TA falls to 2.21\% for Qwen and 1.54\% for Gemma. In this setting, AA is 56.33\% and 53.70\%, \emph{close to a random guess (50\%)}. The effect is smaller, but noticeable, for reachable questions. 

In particular, these results suggest that making connections across methods is challenging. First, the overall \path{distance} between the source and the target method has a large impact, both for trace and answer accuracies. Second, models struggle to connect conditions to values passed through several methods. In RQ2 we measured this through the distance between when a value is defined and when it is tested. For instance, when \path{n_params}=2, for both Qwen and Gemma, this distance was higher for conditionals with errors (mean distance exceeding 6), than without (mean distance between 4 and 5). 

A specific mechanism we identified is TRGEs. For unreachable condition-aware questions, more than 91\% of responses with a TRGE incorrectly report that the target is reachable. Without such an error, fewer than 1.3\% do so.
A trace can contain a guard error even when the answer is correct, but TRGEs are strongly associated with incorrect answers.

Regarding \path{class_size}, we observed a discrepancy where answer accuracy \emph{increased} for unreachable question, but decreased for reachable questions, while trace accuracy decreased across the board, particularly for unreachable questions.
Such a result is consistent with the hypothesis that models can be ``right for the wrong reasons'' in some situations.  Class size has a major impact on the model's context size. Other parameters with a smaller impact on context size (\path{n_comment}, \path{n_loops}, \path{n_vars}) have a smaller negative impact, echoing other studies that highlighted difficulties in handling long context \cite{liu2024lost}. 

\subsection{Reasoning Efficiency}

While the models could reason about reachability with some degree of success, they used a high reasoning budget, making them expensive to run. We preliminary studies to regulate the reasoning and output budgets, selecting values minimizing the rate of non responses. We allowed up to 32,768 reasoning tokens per question, yet trace accuracy was 69.23\% for Qwen and 57.51\% for Gemma. Among the 37,978 questions both models answered correctly, Qwen generated an estimated 5,122 reasoning tokens per response on average. Its trace was valid for 78.81\% of those questions; Gemma's trace was valid for 68.94\%. Despite the large budget, correct answers still often came with invalid traces.

\section{Threats to Validity}
\label{sec:threats}

\subsubsection{Construct Validity}

The trace is a model output and does not reveal its internal reasoning. Trace requirements also differ: a reachable trace must end at the target, while an unreachable trace must cover the complete reachable region. The distance has a different definition in each group. For reachable questions, it is the target's position in a reference exploration; for unreachable ones, it is the number of other methods reachable from the source. Neither is a shortest-path distance. Guard-error measurements are limited to guards exposed in returned traces with unambiguous attribution, so they do not capture every possible guard error. Unparseable answers or traces count as incorrect.

\subsubsection{Internal Validity}

We ensured reachability by compiling and instrumenting all generated classes to check the executable graph and question labels.
We evaluate two models with one prompt and one response per question. Reasoning budgets, quantization, and other inference settings may affect their responses. We do not measure variation across repeated runs, although the large number of queries mitigates this.
To ensure reproducibility, we will make \benchmark, the model outputs (reasoning and final answers), and the \genalgo generation, inference, and evaluation scripts available.

\subsubsection{External Validity}

We generated Java classes with a fixed execution context. The executable call graph is a tree, without cycles or multiple executable paths to a method. Calls behind false conditions can connect branches in the source code, but do not add executable edges. We also exclude interactions between classes and reachability that depends on evolving shared state. These simplifications limit how far the results generalize to real projects, or other languages and settings.

The generated code has no semantic cues by design. Method names and comments do not describe behavior. The added comments, variables, and loops do not change which benchmark methods execute. This allows us to vary apparent complexity without changing reachability, but does not assess how models use meaningful names or comments in real projects.

\subsubsection{Conclusion Validity}

We select reachable and unreachable questions using fixed quotas for each distance. The quotas provide comparable groups, but may not reflect question frequencies in real projects. Generating additional classes to meet a quota may also affect which structures enter the dataset.
Several parameters change more than one property. For example, increasing class size also changes graph structure and prompt length. Questions from the same class are related, so they are not independent observations. We report descriptive comparisons and do not isolate the effect of class size. An association between a guard error and an incorrect answer also does not establish that the error caused the answer.

\section{Related Work}
\label{sec:related-work}

\subsubsection{Task-specific benchmarks}

A large part of the evaluation of code-oriented LLMs focuses on whether a model can complete a practical task. Those being too many to list, we mention only a representative few. For code generation, HumanEval, MBPP, and APPS evaluate this by checking generated programs against tests~\cite{chen2021codex,austin2021program,hendrycks2021apps}. CodeXGLUE extends evaluation to both understanding and generation~\cite{lu2021codexglue}, while LiveCodeBench also includes execution and test-output prediction~\cite{jain2025livecodebench}. BigCodeBench considers tasks involving the composition of library calls~\cite{zhuo2025bigcodebench}.

Other evaluations consider problems closer to repository-level development. SWE-bench asks models to resolve issues~\cite{jimenez2024swebench}, while Defects4J provides real Java defects and tests for repair studies~\cite{just2014defects4j}. These settings assess whether a system can complete a task, but tasks may require multiple capabilities, making it difficult to pinpoint the cause of failure.

\subsubsection{Evaluating Specific Properties of Program Behavior}

Other works reduce the scope of the task with the objective of examining specific aspects of program understanding. CRUXEval asks models to predict inputs or outputs for short Python functions, while REval evaluates predictions about runtime behavior and intermediate states~\cite{gu2024cruxeval,chen2025reval}. Xie et al.'s CoRE considers static data and control dependencies and information flow, whereas Gao et al.'s CoRE examines implementation invariance and intermediate execution-state prediction~\cite{xie2025core,gao2026core}. This allows model capabilities to be studied through properties that can be evaluated more directly.

Some benchmarks examine relationships between calls. SemBench includes function reachability, defined by connectivity in a static call graph over real-world C programs~\cite{xu2026semb}. TraceEval asks models to recover runtime call structures from repository-derived programs, with edges verified through execution~\cite{li2026traceeval}. CABRA also uses generated call-graph transformations to control difficulty, although its tasks concern code editing with coding agents~\cite{balepur2026cabra}. These works provide related approaches to evaluating code behavior, but differ in the questions asked and the information returned by the model.

\subsubsection{Position of \benchmark}
Several
\benchmark complements existing benchmarks by providing a controlled setting for diagnosing model behavior. Building on call-graph analysis~\cite{grove2001framework,tip2000scalable}, it evaluates whether a target method is reached from a source under a given execution context, accounting for conditions that may disable calls. A configurable generation algorithm varies program structure, guarded calls, and values passed between methods, allowing us to study their effects on model performance. By evaluating answers and traces separately, \benchmark distinguishes correct reachability predictions from valid explorations of executable calls. This approach complements repository-derived evaluations while covering a narrower range of Java behavior.

\section{Conclusion}
\label{sec:conclusion}

We presented \benchmark, a benchmark for studying method reachability in generated Java programs with 46,656 reachability questions across 1,232 classes. \genalgo, its construction algorithm controls the call structure, guarded calls, and values passed between methods.

We evaluated Qwen~3.6 and Gemma~4 across reachable and unreachable questions, evaluating AA and TA.
Our results suggest that models can reason about reachability in simpler scenarios, but struggle with more complex scenarios (conditionals, long distance, large context). Even when the answer was correct, traces could omit reachable methods or include unreachable methods. TA proved particularly challenging. In the hardest scenarios, AA was barely above random chance. 

Even when successful, the model did so at a high reasoning cost (thousands of tokens). These challenging scenarios represent cases where models are reasoning on large and complex code structures. These difficulties may apply beyond the limited setting of reachability. Future work should explore how to facilitate reasoning on large and complex code structures at a lower cost. We envision \benchmark as a tool to measure progress on these tasks.

\clearpage
\bibliographystyle{IEEEtran}
\bibliography{bibliography/references}

\clearpage
 
\end{document}